\documentclass[conference]{IEEEtran}
\IEEEoverridecommandlockouts
\usepackage{cite}
\usepackage{amsmath,amssymb,amsfonts}
\usepackage{algorithm}
\usepackage{algorithmic}
\usepackage{graphicx}
\usepackage{textcomp}
\usepackage{xcolor}
\usepackage{multirow}
\usepackage{booktabs}
\usepackage{tikz}
\usetikzlibrary{arrows.meta,positioning,calc}
\usepackage[hidelinks]{hyperref}
\usepackage{kotex}   

\graphicspath{{./}{figures/}{Figures/}{figure/}{Figure/}{img/}{images/}}
\makeatletter
\def\input@path{{./}{tables/}{Tables/}{table/}{Table/}{figures/}{Figure/}}
\makeatother

\newcommand{\Volterm}{Part-Wise Volume Correction}   
\newcommand{\volterm}{part-wise volume correction}

\def\BibTeX{{\rm B\kern-.05em{\sc i\kern-.025em b}\kern-.08em
    T\kern-.1667em\lower.7ex\hbox{E}\kern-.125emX}}
\begin{document}
\raggedbottom

\title{PIVOT: Part-Wise Identification of Volume-Aware Density for Articulated Objects}

\author{Junhyeok Lee\textsuperscript{*}, Yuseong Cheon\textsuperscript{*}, Sangwoo Han, Chihun Yu, Hyesung Lee, Jeongseob Lee, and Yongseok Lee\textsuperscript{$\dagger$}
\thanks{\textsuperscript{$\dagger$}Corresponding author: Yongseok Lee (\texttt{yslee@dgist.ac.kr}).}%
}

\maketitle

\begin{abstract}
Articulated objects (e.g., laptops, scissors, sunglasses) are common in daily life, and robot policies that manipulate them are increasingly trained in simulation.
These policies transfer to the real world only when the simulated objects behave like the real ones, which requires assets that are accurate not only in appearance, geometry, and articulation, but also in physical properties such as volume and density.
However, existing vision-based methods, including vision-language models (VLMs), infer volume and density only at the object level from appearance priors, whereas interaction-based methods measure density accurately but only for rigid bodies.
To address these limitations, we propose PIVOT, a human-in-the-loop (HIL) pipeline that identifies volume and density at the part level.
PIVOT corrects each part's volume and suggests the joint configuration most informative for per-part densities; after the user adjusts the object accordingly, the robot measures the wrenches and updates the densities.
We evaluated PIVOT on articulated chains in simulation and on three real articulated objects with a single RGB-D camera, a 6-DoF arm, and a force-torque (F/T) sensor.
PIVOT achieves average per-part volume and density errors of 7.07\% and 12.33\%, outperforming vision-based baselines, and its sim-ready assets reproduce the real-world motion in simulation.
\end{abstract}

\section{Introduction}

Robots in homes and workspaces frequently handle articulated objects (e.g., laptops, stands, and foldable phones), and their policies are often trained and evaluated in simulation before deployment.
This requires simulation assets that represent not only the appearance, geometry, and articulation of these objects, but also their physical properties.
Unlike rigid objects, articulated objects consist of multiple connected parts, so their physical properties must be identified at the part level.
Since the spatial distribution of mass changes with the joint configuration, incorrect per-part masses cause the simulated object to move differently from the real one, which can hinder policy learning.

\begin{figure}[tbp]
\centering
\includegraphics[width=\linewidth]{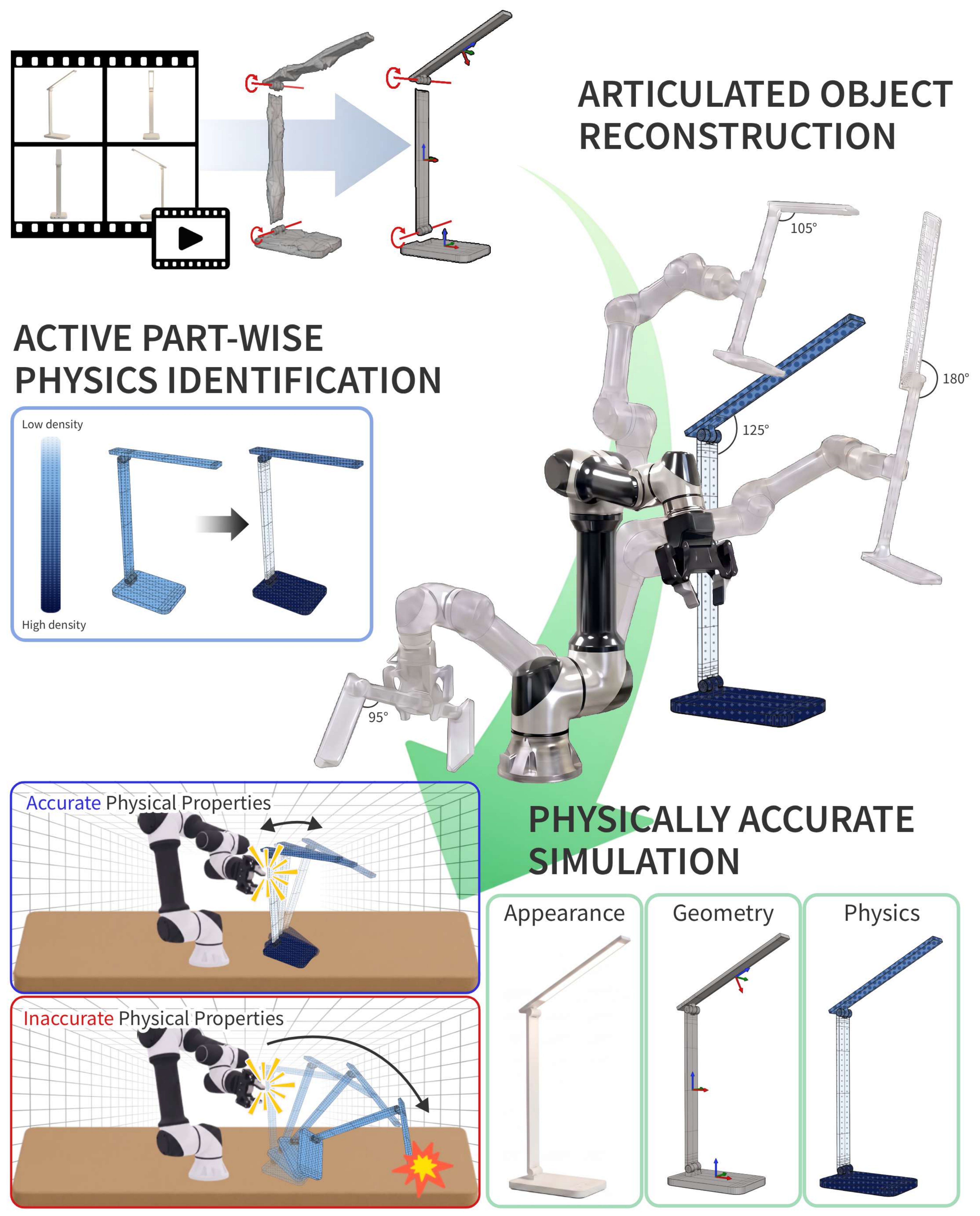}
\caption{\textbf{Overview of PIVOT.} Our pipeline reconstructs a real object into a physically accurate, sim-ready articulated asset with Gaussian splatting, meshes, volume, and density, which can be imported into simulation for robot learning.}

\label{fig:teaser}
\end{figure}

Prior work on articulated-object reconstruction has mainly focused on appearance, geometry, and articulation~\cite{jiang2022ditto,lee2026rora}, while physical properties have largely been estimated using vision-based methods, including VLMs~\cite{shuai2025pugs,chopra2026physgs,cao2026physx,le2026siphy}.
These methods infer physical properties from appearance and material priors, which may not reflect the actual properties of the object.
Moreover, they typically correct volume at the object level, which does not guarantee accurate part volumes because errors across parts can cancel out.
Interaction-based methods, in contrast, identify physical properties from robot measurements, but have primarily been developed for rigid bodies~\cite{pfaff2025scalable,nadeau2023sum,nadeau2022fast}, leaving articulated-object identification largely unexplored~\cite{kumar2019estimating,he2026rigpi}.
For an articulated object, a single excitation trajectory cannot determine how the mass is distributed among its parts; part-wise identification therefore requires measurements under different joint configurations (Sec.~\ref{sec:params}).

To this end, we propose PIVOT (Fig.~\ref{fig:teaser}), a human-in-the-loop (HIL) pipeline that identifies the part-wise volume and density of articulated objects by measuring them under different joint configurations.
Built on the part-level reconstruction of~\cite{lee2026rora}, PIVOT first corrects the volume of each part, then suggests the joint configuration with the largest expected reduction in the uncertainty of the part densities.
The operator adjusts the object to this configuration, and the robot measures the wrenches to update the density estimates over repeated rounds. Our contributions are:

\begin{itemize}
    \item \textbf{Part-Wise Volume Correction:} Multi-view-consistent mesh correction followed by PCA-based resizing of each part, which substantially reduces the part-wise volume error of the raw reconstruction.
    \item \textbf{Information-Gain-Based Joint Configuration Suggestion:} Suggestion of the joint configuration that most reduces the uncertainty of the part densities, computed from the object geometry alone.
    \item \textbf{Physically Accurate Sim-Ready Asset Generation:} Sim-ready asset generation with identified part-wise volumes and densities, which reproduces the motion of the real objects in simulation.
\end{itemize}
\section{Related Work}

\subsection{Real-to-Sim in Robotics}

Real-to-sim creates digital replicas of objects and scenes for robot learning and evaluation while reducing effort in real-world operation. Representative methods for rigid-body assets are as follows: Geometric Real2Sim2Real reconstructs object meshes from depth observations for simulation-based grasp learning~\cite{wang2023real2sim2real}. Google Scanned Objects releases over one thousand household-object scans preprocessed for robotics simulators, but its pipeline relies on dedicated acquisition and provides limited object-specific physics~\cite{downs2022google}. RialTo instead uses a user-guided interface to construct digital twins for robust policies~\cite{torne2024reconciling}. Scalable Real2Sim combines object-centric visual and collision geometry with physics parameter identification in an autonomous pick-and-place workflow limited to rigid bodies~\cite {pfaff2025scalable}. For articulated objects, Ditto recovers appearance, parts, and kinematics~\cite{jiang2022ditto}. RORA, our reconstruction backbone, exports part-bound Gaussians, meshes, and a URDF through HIL joint proposals~\cite{lee2026rora}, while ArtVIP and JODA provide modeled assets or compose joint behavior~\cite{jin2026artvip,gao2026joda}. These methods establish geometry, articulation, or physics identification for rigid bodies, while PIVOT combines part-level articulated reconstruction with physics identification to produce accurate sim-ready assets.

\subsection{Physical Property Inference from Vision}

Vision-language methods infer physical properties in 3D representations. NeRF2Physics maps language-embedded features to spatial properties~\cite{zhai2024physical}, while GaussianProperty transfers LMM predictions from segmented images to 3D Gaussians~\cite{xu2025gaussianproperty}. PhysX-Omni derives volumes from generated geometry and assigns material-based properties, while PhysGS and SiPhy infer properties from visual and language cues~\cite{cao2026physx,chopra2026physgs,le2026siphy}. PUGS additionally rescales volumes using a VLM-predicted volume not at the part level~\cite{shuai2025pugs}. Prior methods scale without robot interaction, but they do not identify each articulated link's density from physical measurements. Moreover, an accurate total volume of the object does not ensure accurate part volumes because errors can cancel across parts. PIVOT therefore separates parts through part-wise refinement and corrects each part's volume using dimensions measured from depth observations before density identification.

\subsection{Interaction-Based Physical Property Estimation}

Robot interaction methods for rigid bodies enable actual physics-grounded identification~\cite{atkeson1986estimation,4650672,nadeau2022fast,pfaff2025scalable} and mass-distribution estimation from slow motions including dynamic excitation or tactile feedback~\cite{nadeau2023sum,10342506}. For articulated objects, robotic policies estimate mass distributions~\cite{kumar2019estimating}, while RigPI combines VLM initialization, F/T sensing, and differentiable simulation for physics identification~\cite{he2026rigpi}. Prior work selects actions from physics-based information gain with the concept of uncertainty~\cite{eppner2018physics,hausman2015active,jin2025learning}, analyzes observability, designs excitation trajectories, or learns exploration policies~\cite{wensing2024geometric,gautier1992exciting,swevers1997optimal,memmel2024asid}. Unlike these rigid-body methods, PIVOT identifies multi-part densities by suggesting informative joint configurations.
\section{Methods}

\begin{figure*}[!t]
\centering
\includegraphics[width=\textwidth]{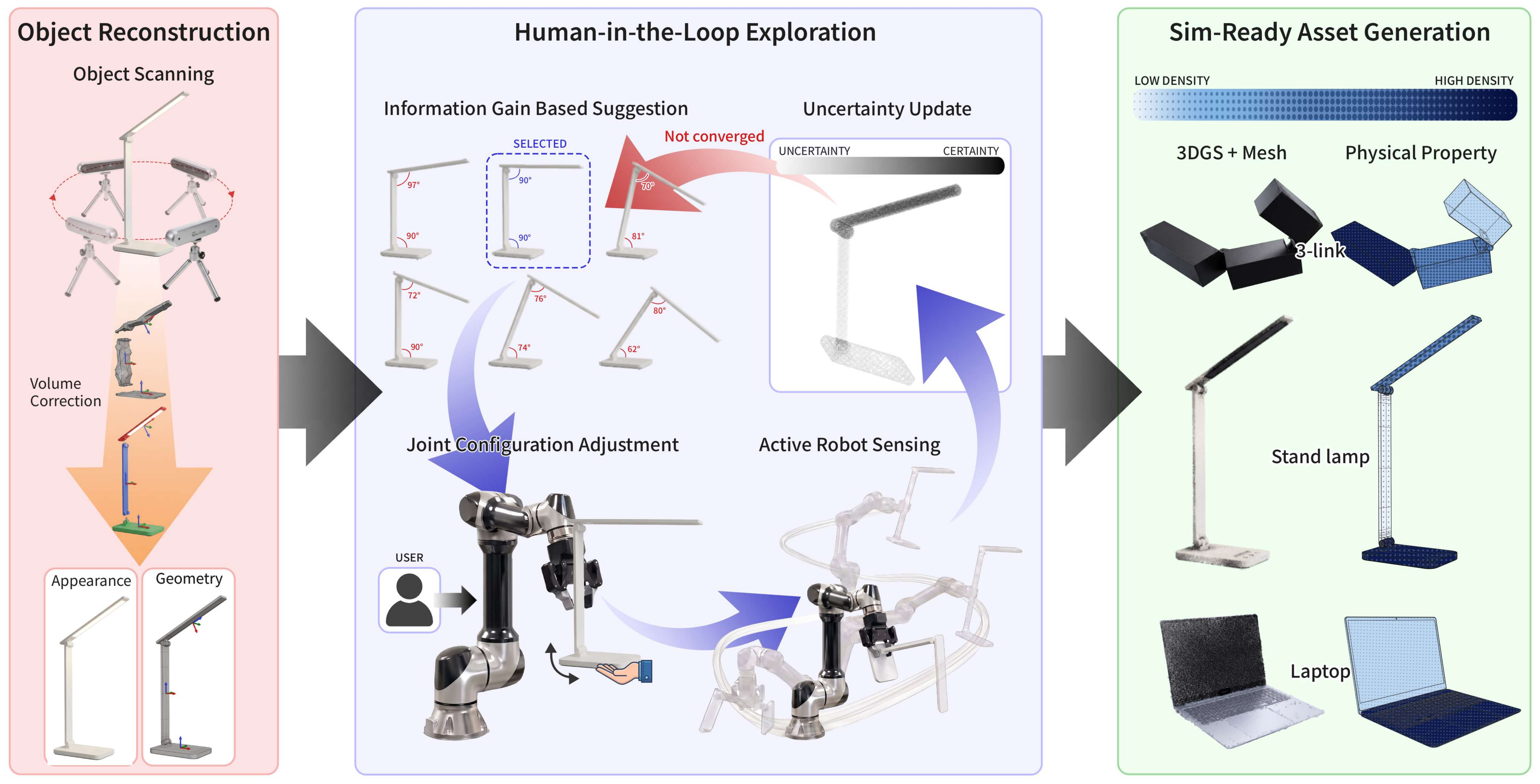}
\caption{\textbf{Pipeline of PIVOT.} The method consists of three stages: object reconstruction, HIL exploration, and sim-ready asset generation. In the exploration stage, an operator adjusts the joint configuration suggested by the algorithm.}

\label{fig:pipeline}
\end{figure*}

Fig.~\ref{fig:pipeline} shows the three stages of PIVOT. (A)~\emph{Object Reconstruction} turns an RGB-D video into part-level meshes with volume correction and joint articulation (Sec.~\ref{sec:recon}). (B)~\emph{HIL Exploration} is a measurement loop in which the operator adjusts the joint configuration that the algorithm suggests and the robot actively senses wrenches until every part density is certified (Sec.~\ref{sec:densityid}). (C)~\emph{Sim-Ready Asset Generation} exports an asset with the identified physics (i.e., mass, center of mass, and inertia), computed under the part-wise uniform-density assumption (Sec.~\ref{sec:assetgen}).

\subsection{Object Reconstruction and Correction}
\label{sec:recon}

\subsubsection{Initial Asset Reconstruction}
\label{sec:partrefinement}
We reconstruct a static object from a single RGB-D sequence captured from multiple viewpoints. Camera poses are estimated using COLMAP~\cite{7780814}, and an initial mesh is extracted from an optimized 2D Gaussian Splatting (2DGS) representation~\cite{10.1145/3641519.3657428}. SAM3-based masks~\cite{Carion2025SAM3S} are used to remove the background and segment the object into individually labeled parts. We check depth consistency between the reconstructed mesh and the original RGB-D observations across multiple views to automatically remove unsupported floating fragments and spurious protrusions. The unobserved bottom region and remaining holes are then filled to obtain a watertight mesh, after which users select and add joints to the segmented object with an interactive articulation procedure~\cite{lee2026rora}. The resulting part meshes, labels, and joint information serve as inputs to the subsequent part-wise volume correction.

\subsubsection{Part-Wise Volume Correction}
\label{sec:geom}
Density is identified as mass over volume, so any error in a part's volume enters its density one-to-one (Sec.~\ref{sec:params}); the part volumes must therefore be corrected before identification. For objects with thin components, such as laptops and articulated lamps, GS-based reconstruction can recover the overall shape while retaining thickness errors~\cite{10.1145/3641519.3657428}. Our correction directly adjusts each articulated part's mesh dimensions. We recover metric dimensions from the raw depth data of the same RGB-D sequence used for reconstruction and define a separate PCA frame for each part segmented and labeled during refinement. The measured dimensions are applied along each part's principal axes to correct its geometry and obtain the volumes required for subsequent density identification. Algorithm~\ref{alg:volume} summarizes the procedure.

\begin{algorithm}[t]
\caption{\Volterm}
\label{alg:volume}
\small 
\begin{algorithmic}[1]
\STATE Align mesh and original RGB-D coordinates
\STATE Compute PCA axes for each segmented and labeled part
\STATE Project part labels into the original RGB-D views using COLMAP cameras~\cite{7780814}
\STATE Back-project valid depth and measure axis-wise extents
\STATE Take the median of the three highest-quality measurements per axis
\STATE Resize parts to target dimensions, keeping joint regions fixed
\STATE Compute part volumes from the corrected watertight meshes
\end{algorithmic}
\end{algorithm}

\subsection{HIL Part-Wise Density Identification}
\label{sec:densityid}

\renewcommand{\algorithmicrequire}{\textbf{Input:}}
\renewcommand{\algorithmicensure}{\textbf{Output:}}
\renewcommand{\algorithmiccomment}[1]{\hfill$\triangleright$~\textit{#1}}

\begin{algorithm}[t]
\caption{HIL Part-Wise Density Identification}
\label{alg:density}
\footnotesize
\begin{algorithmic}[1]
\setlength{\itemsep}{0pt}
\setlength{\parskip}{0pt}
\REQUIRE meshes $\{V_i,\bar c_i,\bar J_i\}_{i=1}^{P}$, orbit $q(t)$,
noise $R$, tracker precision $\Sigma_\theta$,
prior $(\mu_0,\Sigma_0)$, round budget $B$, angle tolerance $\epsilon_\theta$
\ENSURE $\hat\rho$, half-widths $\{u_i\}$
\STATE $y_0\leftarrow\textsc{Record}(q)$ \COMMENT{empty gripper}
\STATE $(T_g,\hat\theta_0)\leftarrow\textsc{Track}()$ \COMMENT{operator grasps}
\STATE $(\hat\rho,C)\leftarrow(\mu_0,\Sigma_0)$;\ $\mathcal{D}\leftarrow\varnothing$
\FOR{$r=1$ \TO $B$}
  \STATE $\theta^\star\leftarrow\arg\max_{\theta\in\Theta}\mathrm{IG}(\theta;\hat\rho,C)$ \eqref{eq:ig}
  \IF{$\textsc{Collides}(q,\theta^\star)$} \STATE take the next local optimum \ENDIF
  \REPEAT
    \STATE operator adjusts $\theta^\star$;\ $\hat\theta_r\leftarrow\textsc{Track}()$
  \UNTIL{$|\hat\theta_r-\theta^\star|\le\epsilon_\theta$}
  \STATE $(L_r,c_r)\leftarrow\textsc{Suff}(\textsc{Record}(q)-y_0)$ \eqref{eq:suff}
  \STATE $\mathcal{D}\leftarrow\mathcal{D}\cup\{(L_r,c_r,\hat\theta_r)\}$
  \IF{$r=1$} \STATE $M\leftarrow\textsc{Regress}(y_0,c_1)$; set target $\tau$ \ENDIF
  \STATE $(\hat\rho,\{\hat\delta_r\})\leftarrow\arg\min$ \eqref{eq:fit};\ $(C,\{u_i\})\leftarrow$\eqref{eq:cov}
  \IF{$\max_iu_i\le\tau$} \STATE \textbf{break} \ENDIF
\ENDFOR
\RETURN $\hat\rho$, $\{u_i\}$
\end{algorithmic}
\end{algorithm}

Algorithm~\ref{alg:density} is a HIL measurement process: the operator adjusts the object to a suggested configuration, the robot carries the grasped object along a fixed excitation orbit while the wrist sensor records the wrench, and the recorded wrenches update the part densities. One pass of suggest, adjust, record, and refit is a \emph{round}. The orbit never changes; only the object's joint configuration does, and every round refits all records collected so far, so the estimate and its uncertainty tighten from round to round until every part meets its target. Sec.~\ref{sec:params} states the unknowns and the measurement model and why the information comes from the configurations rather than from the orbit; Sec.~\ref{sec:design} describes how the next configuration is suggested, and Sec.~\ref{sec:estimation} shows how the densities and their intervals are updated and when the loop stops.

\subsubsection{Problem Statement}
\label{sec:params}
\label{sec:theory}
\label{sec:problem}
Under the uniform-density assumption, each part $i$ has a single unknown, its density $\rho_i$, from which its mass, first moment, and inertia follow as $m_i=V_i\rho_i$, $h_i=m_i\bar c_i$, and $I_i=\rho_i\bar J_i$, with the volume $V_i$, centroid $\bar c_i$, and unit-density inertia $\bar J_i$ computed from the mesh. Following~\cite{nadeau2023sum}, $\rho_i$ is treated as an effective density that matches the mass of part $i$, with its center of mass at the mesh centroid; Sec.~\ref{sec:asset} shows that this suffices to reproduce the motion of our real objects. At a configuration $\theta$, the grasped object behaves as a rigid body whose ten lumped parameters are linear in $\rho$,
\begin{equation}
\begin{aligned}
\pi(\theta) &= \Phi(\theta)\,\rho, \qquad
\rho = (\rho_1,\dots,\rho_P)^{\!\top}, \\
\Phi(\theta) &= \big[\varphi_1(\theta)\;\cdots\;\varphi_P(\theta)\big]
\in \mathbb{R}^{10\times P},
\end{aligned}
\label{eq:lumped}
\end{equation}
where $\varphi_i(\theta)$ denotes the unit-density parameters of part $i$, transported to the wrist-sensor frame through the forward kinematics at $\theta$ and the grasp pose $T_g$. Our goal is to identify $\rho$ from wrist wrenches together with an interval that is reliable enough for use in simulation. The inertia is not identified directly but derived from the mesh, because at our excitation speeds the inertial component of the wrench is close to the sensor resolution. Because the measurement depends on $\rho$ only through $m_i=V_i\rho_i$, the identified masses are unaffected by volume error; the derived density, however, inherits it one-to-one and the inertia as $s^2$ for a scale error $s$, which is why the volumes are corrected first (Sec.~\ref{sec:geom}).

\emph{Measurement.} The arm moves the object along a single fixed six-joint orbit $q(t)$, verified to be collision-free for the articulated geometry. The wrist sensor reads
\begin{equation}
w(t)=Y(t)\big[\varphi_{\mathrm{tool}}+\Phi(\theta)\rho\big]+b+\varepsilon,
\qquad \varepsilon\sim\mathcal{N}(0,R),
\label{eq:wrench}
\end{equation}
where $Y(t)\in\mathbb{R}^{6\times10}$ is the rigid-body regressor of the measured arm motion, $\varphi_{\mathrm{tool}}$ contains the gripper parameters, and $b$ is a per-record offset. The gripper term is removed by subtracting an empty-gripper record taken along the same orbit, and the offset is kept in $R$ as a rank-one term. Since $Y$ does not depend on $\theta$ and $\Phi$ does not depend on $t$, each record reduces to a ten-dimensional sufficient statistic: with $W=\sum_tY^{\!\top}R^{-1}Y=L^{\!\top}L$ and $z=\sum_tY^{\!\top}R^{-1}y$,
\begin{equation}
c=L^{-\!\top}z=A(\theta)\,\rho+\epsilon, \;  
A(\theta)=L\Phi(\theta), \; \epsilon\sim\mathcal{N}(0,I_{10}),
\label{eq:suff}
\end{equation}
so one record is one ten-dimensional measurement of $\rho$.

\emph{Grasp.} The grasp point is chosen heuristically. A grasp far from the centroid amplifies the moment signal but adds no information, since the lever arm scales every part's contribution alike, so the operator simply grasps a rigid part where the object is held securely and no slip occurs along the orbit; the tracker reports the resulting $T_g$, which is used as reported. A common grasp offset is nearly collinear with a redistribution of mass among the parts, so estimating it alongside $\rho$ would trade one against the other; what the tracker leaves is instead absorbed by the residual inflation of Sec.~\ref{sec:estimation}.

\emph{Identifiability.} For a fixed orbit, the Fisher information about $\rho$ at $\theta$ factorizes as $F_\rho(\theta)=\Phi(\theta)^{\!\top}W\Phi(\theta)$ with $W$ set by the orbit and the noise alone, so a better orbit, the usual remedy in rigid-body identification~\cite{nadeau2022fast,gautier1992exciting}, rescales $F_\rho$ but cannot change its null space. Let $\gamma=\ell(\alpha_{\max}+\omega_{\max}^2)/g$ for an orbit bounded by $\omega_{\max}$ and $\alpha_{\max}$, with $\ell$ the extent of the object from the sensor; friction-held joints bound the acceleration, so $\gamma\approx0.1$ in our setup. Directions of $\rho$ that change neither the mass nor the first moment about the sensor carry only $O(\gamma^2)$ of the gravity information, so one configuration identifies at most four directions of $\rho$, three once the total mass is known, and only two when the part centroids are collinear (a straight chain, a laptop opened flat); folding a joint is what adds information. Stacking $K$ configurations identifies at most $1+3K$ directions, so $P$ densities require $K_{\min}=\lceil(P-1)/3\rceil$ distinct configurations. This bound is necessary but not sufficient: once full rank is reached, the conditioning is governed by how precisely the angles are known (Sec.~\ref{sec:sim}).

\subsubsection{Information-Gain-Based Configuration Suggestion}
\label{sec:design}
Because $A(\theta)$ depends only on the meshes, the grasp pose, and the orbit, it can be evaluated before any measurement is taken. The operator, however, realizes $\theta$ only to tracker precision, and this angle error is folded into the measurement covariance,
\begin{equation}
\label{eq:reff}
R_{\mathrm{eff}}(\theta)=I+J(\theta)\,\Sigma_\theta\,J(\theta)^{\!\top},\qquad
J=\frac{\partial A(\theta)\hat\rho}{\partial\theta},
\end{equation}
with $\Sigma_\theta=\operatorname{diag}\big(\max(\eta|\theta_j|,\sigma_{\min})^2\big)$,
so that a configuration whose wrench is sensitive to the joint angle is credited with less information. Let $C_K$ denote the posterior covariance $C$ of \eqref{eq:cov} after the $K$ records collected so far, with $C_K=\Sigma_0$ before the first record. The next configuration maximizes the information gain $\mathrm{IG}(\theta;\hat\rho, C)$, the expected reduction in the log-volume of the confidence ellipsoid, over the joint box,
\begin{equation}
\begin{aligned}
\theta^\star=\operatorname*{arg\,max}_{\theta\in\Theta}\;&
\tfrac12\big[\log\det C_K-\log\det C_+(\theta)\big],\\
C_+(\theta)^{-1}&=C_K^{-1}+A(\theta)^{\!\top}R_{\mathrm{eff}}(\theta)^{-1}A(\theta),\\
\text{s.t.}\;&\Theta=\textstyle\prod_j[\theta_j^{\min},\theta_j^{\max}],\\
&\text{orbit collision-free at }\theta.
\end{aligned}
\label{eq:ig}
\end{equation}
This is a D-optimal design~\cite{gautier1992exciting,swevers1997optimal} whose design variable is the articulation of the object rather than the robot orbit. The log-determinant shrinks the uncertainty of all parts together and is smooth; in simulation, it outperformed the A-criterion, which can hide a poorly seen part, and the non-smooth E-criterion, which makes the search cycle. The operator then adjusts the joints until the tracked $\hat\theta$ is within $\epsilon_\theta$ of $\theta^\star$, and this $\hat\theta$ is used in $\Phi(\hat\theta)$.

\subsubsection{Uncertainty-Based Estimation}
\label{sec:estimation}
\label{sec:errors}
\label{sec:grasped}
We use a broad, box-constrained Gaussian prior $\rho\sim\mathcal{N}(\mu_0,\Sigma_0)$, $\rho_{\min}\le\rho_i\le\rho_{\max}$, to keep the problem well defined before full rank is reached. Since the orbit excites the grasped part least, the total mass $M$, regressed after the first record, enters as one additional row $v^{\!\top}\rho=M+\varepsilon_M$ with $v=(V_1,\dots,V_P)^{\!\top}$ and $\varepsilon_M\sim\mathcal{N}(0,\sigma_M^2)$. After each round, all records $r=1,\dots,K$ are refit jointly with angle corrections $\delta_r$:
\begin{equation}
\begin{aligned}
\hat\rho,\{\hat\delta_r\}=\operatorname*{arg\,min}\;&
\sum_r\big\|c_r-L_r\Phi(\hat\theta_r+\delta_r)\,\rho\big\|^2\\
&+\sum_r\|\delta_r\|^2_{\Sigma_\theta^{-1}}
+\|\rho-\mu_0\|^2_{\Sigma_0^{-1}}\\
&+(v^{\!\top}\rho-M)^2/\sigma_M^2\\
\text{s.t.}\;&\rho_{\min}\le\rho\le\rho_{\max}.
\end{aligned}
\label{eq:fit}
\end{equation}
The corrections are what make the estimate robust to the systematic angle error: before a record exists, the error only widens $R_{\mathrm{eff}}$, and once the record exists, $\delta_r$ is estimated jointly with $\rho$, which removes the bias the error would otherwise leave. The fit is initialized at the box-constrained weighted least-squares solution with $\delta_r=0$. The uncertainty is computed from the accumulated information, not from the measured values:
\begin{equation}
\begin{aligned}
C&=\kappa^2\Big(\Sigma_0^{-1}+\sum_rA_r^{\!\top}R_{\mathrm{eff},r}^{-1}A_r
+\sigma_M^{-2}vv^{\!\top}\Big)^{-1},\\
u_i&=\frac{1.96\sqrt{C_{ii}}}{\hat\rho_i},\qquad
\kappa=\max\Big(1,\frac{\|e\|}{\sqrt{\mathrm{dof}}}\Big),
\end{aligned}
\label{eq:cov}
\end{equation}
where $A_r=L_r\Phi(\hat\theta_r)$, $e$ is the whitened residual of \eqref{eq:fit} evaluated at the corrected angles, and $\mathrm{dof}=10K-P-Kn_j$ with $n_j$ joints. Here, $u_i$ is the $95\%$ relative half-width, and $\kappa$ inflates it whenever the fit is worse than the noise model predicts, as an unmodeled grasp-pose error does.

\emph{Escaping Condition.} The loop terminates when $u_i\le\tau$ holds for every part, with a target $\tau$ proportional to the number of unknowns $P$ and fixed after the first record. This rule is based on the hypothesis that the accuracy of the estimate is limited by the conditioning of the stacked regressors rather than by sensor resolution: averaging thousands of samples per record overcomes the resolution limit, whereas the conditioning improves only with additional configurations. A target that grows with $P$ therefore keeps collecting configurations where a resolution-derived target would stop as soon as an interval becomes certifiable. The values of $\tau$ and of the round budget are given in Sec.~\ref{sec:impl}.

\subsection{Sim-Ready Asset Generation}
\label{sec:assetgen}
The converged densities are written back into the corrected meshes: for every part, $m_i=V_i\hat\rho_i$, $h_i=m_i\bar c_i$, and $I_i=\hat\rho_i\bar J_i$ follow from the mesh alone, and the parts, joints, and these inertial parameters are exported as a URDF together with the visual and collision meshes of Sec.~\ref{sec:recon}. The half-widths $u_i$ accompany the asset, so a downstream user knows which part densities are certified and which are not.
\section{Experiments}
\label{sec:exp}

\begin{figure}[tbp]
\centering
\includegraphics[width=\linewidth]{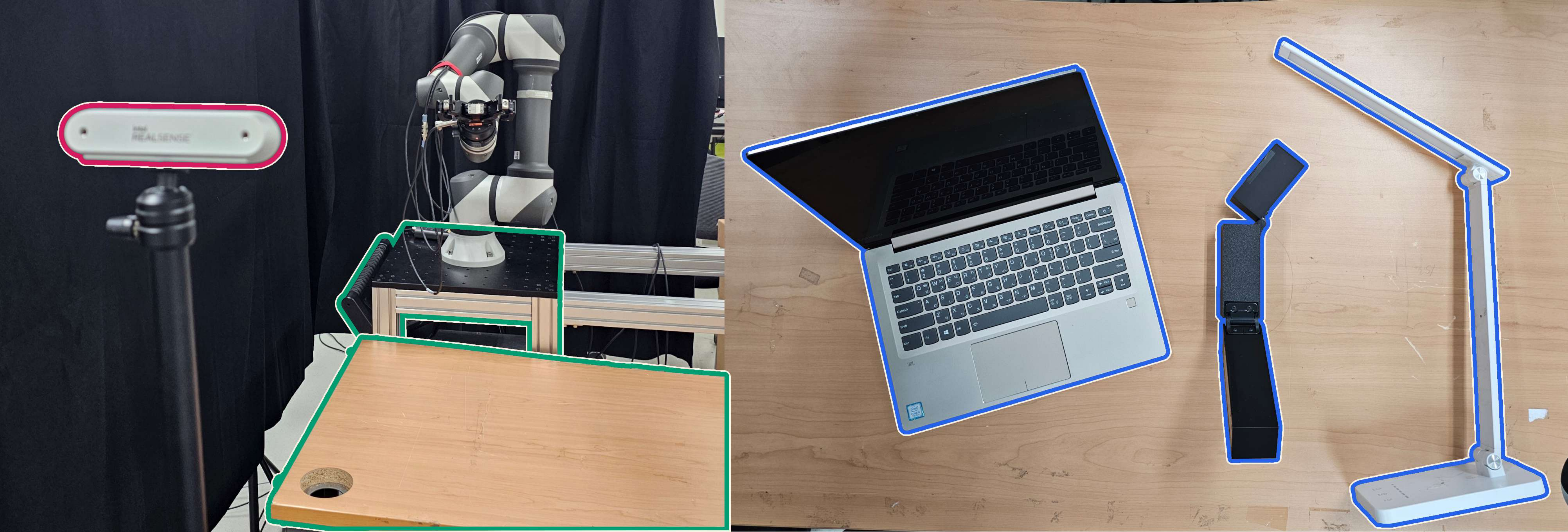}
\caption{\textbf{Experimental setup.} An RB5-850E arm (Rainbow Robotics) with a Robotiq 2F-85 gripper and an AFT200 wrist F/T sensor (Aidin Robotics) records the wrenches. A single RealSense D456 camera (red) handles reconstruction and joint tracking, and the desk and optical table (green) were modeled as collision obstacles. Evaluation objects (right, blue): a laptop ($P=2$), a custom 3-link object ($P=3$), and a stand lamp ($P=3$), with $P$ unknown densities; the 3-link hinges were split equally between adjacent links. This platform was used for all real-world experiments, from object scanning to density identification and asset validation.}
\label{fig:setup}
\label{tab:objects}
\end{figure}

Using the setup and the three objects in Fig.~\ref{fig:setup}, we evaluated part-wise volume correction and density identification against baselines and ground truth, and then tested the assets in simulation and on the real objects.

\subsection{Implementation Details}
\label{sec:impl}

\emph{Robot Sensing.} Because the orbit only rescales the Fisher information without changing its null space (Sec.~\ref{sec:problem}), it was not optimized. A single fixed six-joint orbit, a quintic spline of asymmetric sinusoids, was used with bounds of $38.4^\circ/\mathrm{s}$ and $192^\circ/\mathrm{s^2}$, found experimentally as the largest at which the friction-held joints did not slip; these bounds give $\gamma \approx 0.1$. Wrenches were sampled at $100\,\mathrm{Hz}$ and passed through two causal filters, a $0.3\,\mathrm{s}$ moving average and a $2\,\mathrm{Hz}$ low-pass; the two pipelines were scored separately and averaged, and the loop stopped only when both met the target. The per-record offset term was set to $5\%$ of the sample noise.

\emph{Estimator Settings.} The prior used $\mu_0=1.0$ and $\sigma_0=3.0$ with $[\rho_{\min},\rho_{\max}]=[0.05,20]\,\mathrm{g/cm^3}$, a range broad enough to cover common solid materials. The angle uncertainty used $\eta=5\%$, and $\sigma_{\min}=0.5^\circ$ matched the frame-to-frame scatter of the tracker (Sec.~\ref{sec:real}). The target was $\tau=0.5\%\cdot P$ with a budget of $B=14$ rounds in simulation; on the real robot, the loop was stopped after five rounds (Sec.~\ref{sec:real}). The total mass $M$ was regressed from the force channels of the empty and first loaded records, and $\sigma_M$ was set to the standard deviation of $M$ over repeated measurements.

\emph{Joint Configuration Suggestion.} Problem~\eqref{eq:ig} was solved by L-BFGS-B~\cite{byrd1995lbfgsb}, which handles the joint box $\Theta$ directly, from eight starts in under a second. Optima within the tracker tolerance of an already measured configuration were skipped, since they add little information. The accepted optimum was checked for collisions with a $20\,\mathrm{mm}$ clearance at $\theta$ and at six configurations perturbed by $\pm3^\circ$, which covers the angle tolerance $\epsilon_\theta=3^\circ$. Joint angles and the grasp pose were read by FoundationPose~\cite{wen2024foundationpose}.

\emph{Simulation.} Simulated chains carried the true densities in the plant; the estimator's model received a volume error of fixed random sign per link at the stated magnitude and a Gaussian angle error $\sigma_j=\max(\mathrm{rel}\cdot|\theta_j|,0.5^\circ)$ per joint, applied to both the commanded and the measured angle. Hinges carried a $2\%$ prior and were not scored. Five seeds were run per cell.

\subsection{Volume Measurement Experiment}
\label{sec:vol}
\begin{table}[t]
\caption{Volume Evaluation on Two Objects}
\label{tab:volume}
\centering
\scriptsize
\setlength{\tabcolsep}{2.0pt}
\resizebox{\columnwidth}{!}{%
\begin{tabular}{lcccc}
\toprule
& \multicolumn{2}{c}{Stand lamp} & \multicolumn{2}{c}{Laptop} \\
\cmidrule(lr){2-3}\cmidrule(lr){4-5}
Geometry source & \shortstack{Part MARE\\{[\%]$\downarrow$}} & \shortstack{Total APE\\{[\%]$\downarrow$}} & \shortstack{Part MARE\\{[\%]$\downarrow$}} & \shortstack{Total APE\\{[\%]$\downarrow$}} \\
\midrule
Corrected mesh (Ours)               & \textbf{2.42} & \textbf{1.22} & \textbf{11.72} & 3.62 \\
Raw reconstruction                & 23.94 & 19.38 & 25.16 & \textbf{1.72} \\
Gaussian integration (PUGS~\cite{shuai2025pugs})      & 46.72 & 5.12 & 512.13 & 398.12 \\
Generated geometry (PhysX-Omni~\cite{cao2026physx})   & 43.04 & 29.11 & 547.41 & 540.80 \\
\bottomrule
\end{tabular}}
\end{table}

We evaluated \volterm{} (Sec.~\ref{sec:geom}) by comparing both raw and corrected part volumes against reference volumes for the stand lamp and laptop. Reference volumes were measured by water displacement after disassembly and used only for evaluation. The custom object was excluded because its input geometry was derived from CAD.

Table~\ref{tab:volume} reports part mean absolute relative error (MARE) across parts with equal weighting, and total absolute percentage error (APE) of the summed part volumes. Compared with the raw reconstruction, the corrected mesh reduces part MARE from 23.94\% to 2.42\% for the lamp and from 25.16\% to 11.72\% for the laptop, which is the lowest part MARE among the geometry sources in Table~\ref{tab:volume} for both objects. The lamp's total APE also decreases from 19.38\% to 1.22\%. For the laptop, however, total APE increases from 1.72\% to 3.62\% despite the lower part MARE. This is because total APE is computed after summing part volumes, so that overestimation in one part offsets underestimation in another. Thus, a small total APE does not guarantee the part-volume accuracy required for density identification.

\subsection{Density Identification Experiment}
\label{sec:density}

\subsubsection{Simulation}
\label{sec:sim}
\label{sec:pred}

\begin{figure}[tbp]
\centering
\includegraphics[width=\linewidth]{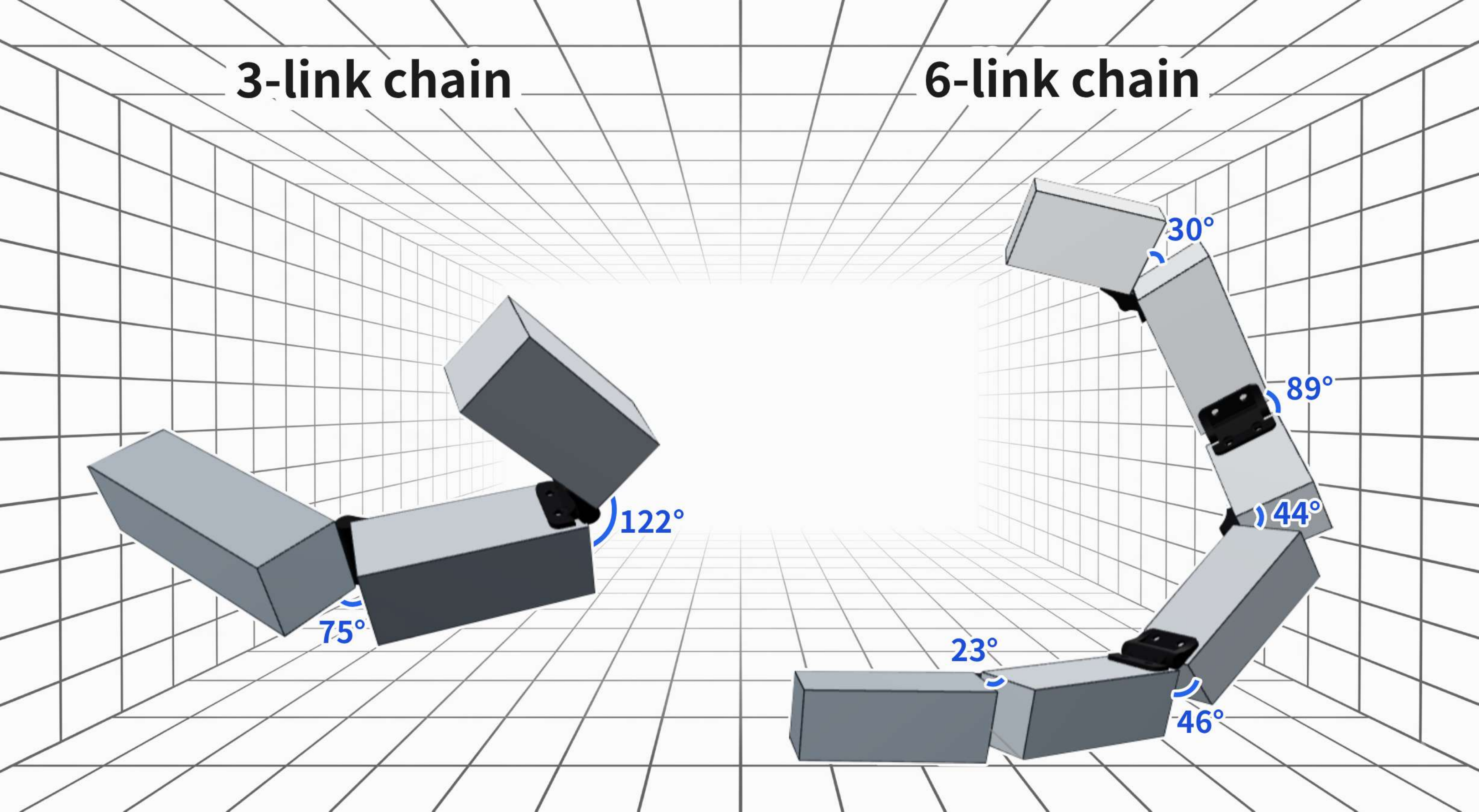}
\caption{\textbf{Simulated articulated chains.} Chains with $N=3$ (left) and $N=6$ (right) links are shown with labeled joint angles. Each hinge was modeled as a separate part, giving $P=2N-1$ unknown densities.}
\label{fig:nlink}
\end{figure}

To test the loop beyond the objects we can build, Alg.~\ref{alg:density} ran unchanged on chains of $N=3$ and $6$ links with friction hinges (Fig.~\ref{fig:nlink}, $P=2N-1$) and injected the two errors that the real pipeline suffers: error in the volumes the estimator believes and error in the angles the tracker reports (Sec.~\ref{sec:impl}). A two-link chain was also run and behaved in the same way as the three-link one. Table~\ref{tab:nlink} reports five seeds per cell; every trial converged within the budget.

\begin{table}[!htbp]
\caption{Density Identification on Simulated Chains}
\label{tab:nlink}
\centering
\scriptsize
\setlength{\tabcolsep}{2.5pt}
\begin{tabular}{cccccc}
\toprule
\multicolumn{2}{c}{Injected error} & \multicolumn{2}{c}{Density error [\%] $\downarrow$} & \multicolumn{2}{c}{Configurations (conv.) $\downarrow$} \\
\cmidrule(lr){1-2}\cmidrule(lr){3-4}\cmidrule(lr){5-6}
Vol. & Ang. & $N{=}3$ ($P{=}5$) & $N{=}6$ ($P{=}11$) & $N{=}3$ ($P{=}5$) & $N{=}6$ ($P{=}11$) \\
\midrule
$1\%$ & $1\%$ & 1.0 $\pm$ 0.1 & 1.1 $\pm$ 0.2 & 2.0 (5/5) & 5.8 (5/5) \\
$5\%$ & $1\%$ & 5.0 $\pm$ 0.4 & 4.7 $\pm$ 0.3 & 2.0 (5/5) & 5.4 (5/5) \\
$1\%$ & $5\%$ & \textbf{1.0} $\pm$ 0.1 & \textbf{1.1} $\pm$ 0.2 & 2.0 (5/5) & \textbf{6.0} (5/5) \\
$5\%$ & $5\%$ & \textbf{5.0} $\pm$ 0.4 & \textbf{5.0} $\pm$ 0.6 & 2.0 (5/5) & \textbf{7.4} (5/5) \\

\bottomrule
\end{tabular}
\end{table}

Volume error is inherited one-to-one: $1\%$ in gives $1.0\%$ out and $5\%$ gives $5.0\%$ at every $N$; the sensor measures mass, and volume only converts it (Sec.~\ref{sec:params}). Angle error, in contrast, costs rounds rather than accuracy: raising it from $1\%$ to $5\%$ leaves the mean density error unchanged at every $N$. The three-link chain stays at $K_{\min}=2$ configurations, where no further reduction is possible; at eleven unknowns the count rises above $K_{\min}=4$, most clearly with $5\%$ volume error ($5.4$ to $7.4$). This is because the angle uncertainty inflates $R_{\mathrm{eff}}$ in \eqref{eq:reff} and the corrections $\delta_r$ of \eqref{eq:fit} consume degrees of freedom, so each record reduces the uncertainty less. Thus, volume error sets the density accuracy, whereas angle error slows the reduction of uncertainty and increases the number of rounds without preventing convergence.

\subsubsection{Real-World}
\label{sec:real}

\begin{figure*}[!t]
  \centering
\includegraphics[width=\textwidth]{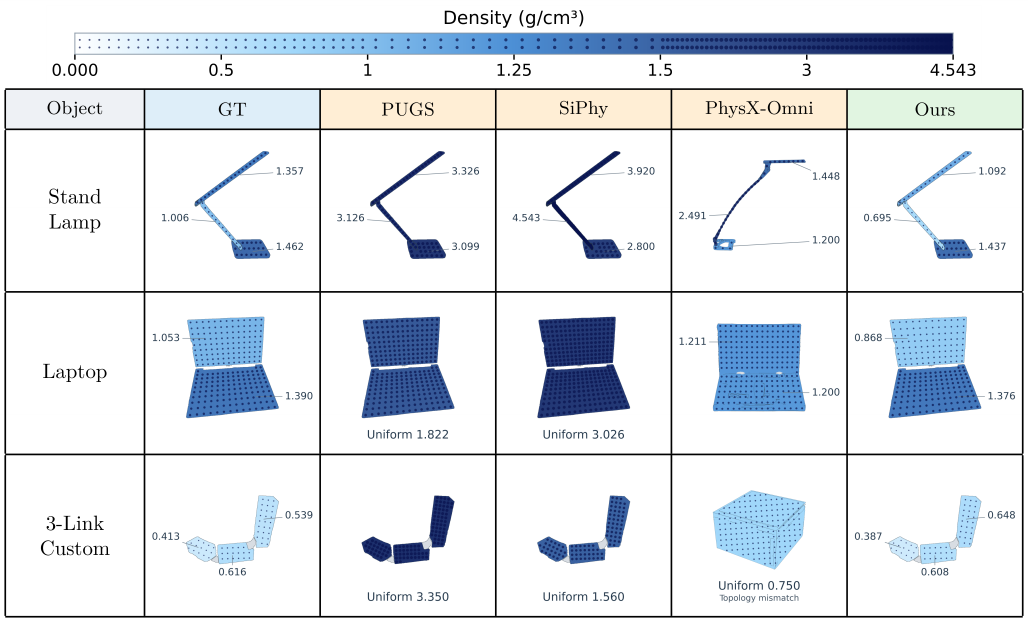}
\caption{\textbf{Per-part density of the three objects.} Color encodes absolute density on a shared nonlinear scale from $0$ to $4.543\,\mathrm{g/cm^3}$; dot area is proportional to density and dots are illustrative. Numeric labels indicate densities in $\mathrm{g/cm^3}$. GT, PUGS, SiPhy, and ours share the same reference image and part masks, whereas PhysX-Omni uses its own generated geometry. Hinges are omitted.}
  \label{fig:densitygrid}
\end{figure*}

\begin{table}[tbp]
\caption{Per-Part Density Errors on Three Real Objects}
\label{tab:real}
\centering
\scriptsize
\setlength{\tabcolsep}{4pt}
\resizebox{\ifdim\width>\columnwidth\columnwidth\else\width\fi}{!}{%
\begin{tabular}{llccccc}
\toprule
& & $\rho\,(\mathrm{g/cm^3})$ & \multicolumn{4}{c}{Density error [\%] $\downarrow$} \\
\cmidrule(lr){3-3}\cmidrule(lr){4-7}
Object & Part & GT & PUGS & SiPhy & PhysX-Omni & Ours \\
\midrule
\multirow{3}{*}{Stand lamp}
 & Base    & 1.462 & 112.0 &  91.5 &  17.9 & \textbf{1.7} \\
 & Support & 1.006 & 210.8 & 351.6 & 128.7 & \textbf{30.9} \\
 & Head    & 1.357 & 145.1 & 188.9 & \textbf{10.5} & 19.6 \\
\midrule
\multirow{2}{*}{Laptop}
 & Display & 1.053 &  73.1 & 203.4 &  53.5 & \textbf{17.6} \\
 & Base    & 1.390 &  31.1 & 129.8 &   8.4 & \textbf{1.0} \\
\midrule
\multirow{3}{*}{3-link}
 & Link 0  & 0.413 & 711.3 & 277.8 &  81.6 & \textbf{6.3} \\
 & Link 1  & 0.616 & 443.7 & 153.2 &  21.7 & \textbf{1.3} \\
 & Link 2  & 0.539 & 521.4 & 189.3 &  39.1 & \textbf{20.2} \\
\midrule
\multicolumn{3}{l}{Average} & 281.1 & 198.2 & 45.2 & \textbf{12.3} \\
\bottomrule
\end{tabular}}
\end{table}

For the real objects, Algorithm~\ref{alg:density} ran unchanged with measured wrenches; the volumes came from Sec.~\ref{sec:vol} (Table~\ref{tab:volume}), except for the 3-link object printed from CAD, and the tracker's angle scatter was $0.4$--$0.6^\circ$ per joint.

Table~\ref{tab:real} lists the errors after five rounds. They range from $1.0$ to $30.9\%$, larger than in simulation, since the real sensor adds colored drift and offset that do not average out like the white noise of \eqref{eq:wrench}; parts with a weak gravity signal, such as the laptop display and the grasped lamp support, are affected the most. This is reflected in $\kappa$, which is $6.9$ (lamp) and $5.0$ (3-link) against $\approx1$ in simulation, and the $95\%$ half-widths still cover the truth on every part of both objects. None of the three objects met $\tau$: the drift relative to the empty-gripper record persisted, and the remaining signal approached the sensor resolution, so the error stayed at the same level after five rounds. Residual grasp-pose error from the single-camera tracker also contributes, which $\kappa$ absorbs as designed (Sec.~\ref{sec:estimation}). Even without meeting $\tau$, the reported intervals remained calibrated, so the loop signals when hardware limits the accuracy instead of returning an overconfident estimate.

The vision baselines fail differently. PUGS and SiPhy overestimate every lamp part by $90$--$350\%$ and every 3-link link by $150$--$710\%$. PhysX-Omni, the strongest baseline, predicts physical properties with a VLM trained on a large annotated asset dataset. For a common category such as the lamp, this learned prior can be accurate and even outperforms ours on the lamp head; for the custom 3-link object, which lies outside that distribution, it predicts a wooden table with $0.75\,\mathrm{g/cm^3}$ for every link, leaving $22$--$82\%$ error where ours is $1$--$20\%$. On the lamp, all three baselines also invert the density ordering of the parts, which ours recovers (Fig.~\ref{fig:densitygrid}); visual priors yield a material class, not a measurement.

\subsection{Sim-Ready Asset Validation}
\label{sec:asset}

\begin{figure}[tbp]
\centering
\newlength{\figsixh}
\settoheight{\figsixh}{\includegraphics[width=0.95\linewidth]{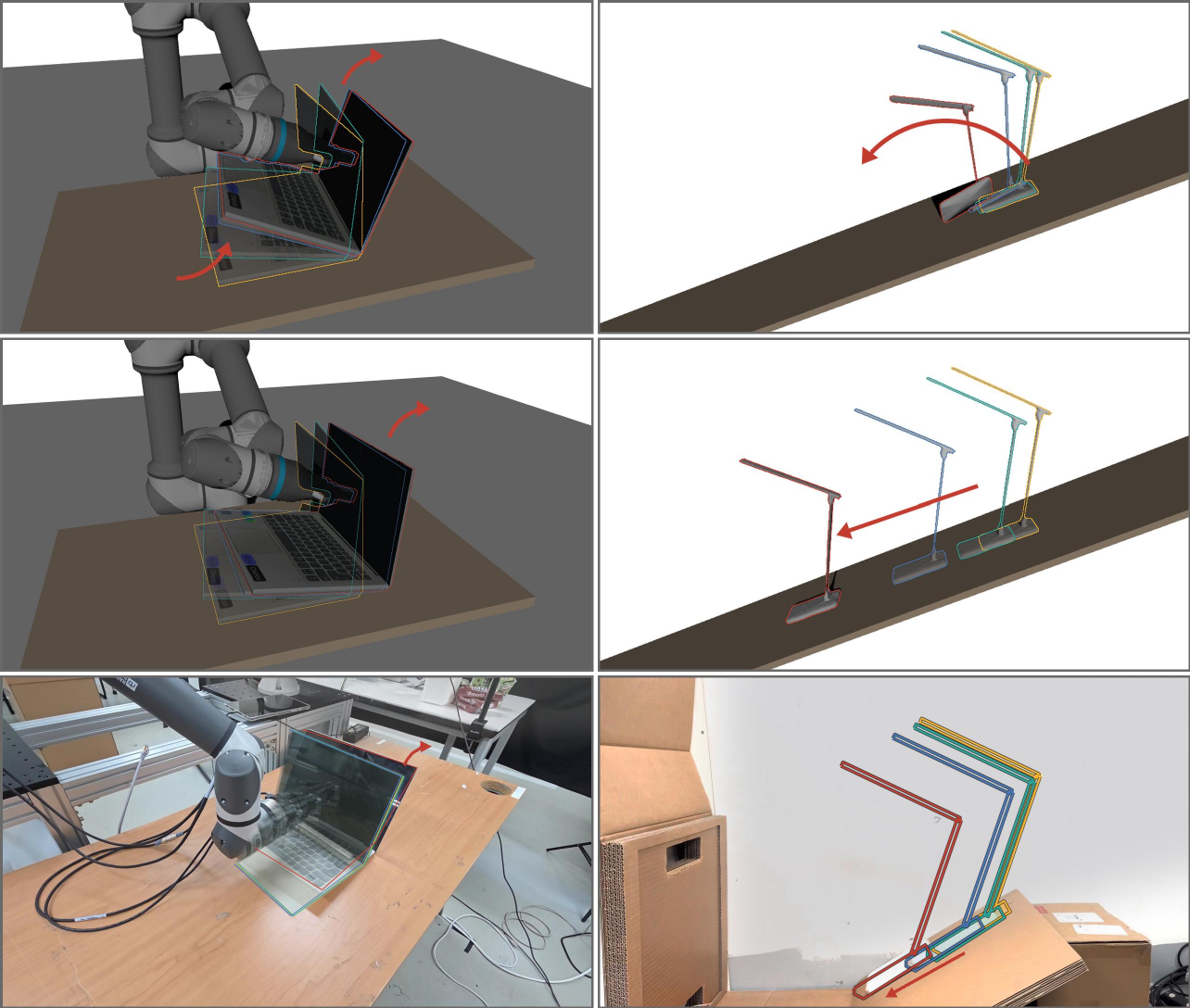}}
{\footnotesize\hspace*{0.05\linewidth}\makebox[0.475\linewidth]{\textbf{Laptop display push}}\makebox[0.475\linewidth]{\textbf{Stand lamp release}}}\\[1pt]
\makebox[0.05\linewidth]{\rotatebox{90}{\footnotesize\makebox[\dimexpr\figsixh/3\relax]{\textbf{Real}}\makebox[\dimexpr\figsixh/3\relax]{\textbf{After PIVOT}}\makebox[\dimexpr\figsixh/3\relax]{\textbf{Before PIVOT}}}}%
\includegraphics[width=0.95\linewidth]{Figure/figure6.pdf}
\caption{\textbf{Effect of the identified physical properties.} Before PIVOT, every part is assigned the density of water ($1.0\,\mathrm{g/cm^3}$); after PIVOT, the per-part densities identified by our method are used; the bottom row shows the real objects. All object joints are locked. Four recorded states are overlaid at matching time steps; red arrows denote the motion direction.}
\label{fig:demo}
\end{figure}

To verify the physical properties of the assets, we compared their motion in simulation with the real objects, both before and after PIVOT. All object joints were locked during these tests so that the outcome depended on the mass distribution alone, not on joint friction or damping. Two scenarios were used (Fig.~\ref{fig:demo}): (1) pushing the laptop display and (2) releasing the stand lamp on a ramp. Before PIVOT, every part was assigned the density of water ($1.0\,\mathrm{g/cm^3}$), which is also the prior mean $\mu_0$ of the estimator; after PIVOT, the assets used the identified part-wise densities. In both scenarios, only the assets after PIVOT reproduce the real outcome.
\section{Conclusion}

A sim-ready articulated asset needs accurate volume and density by part, and neither vision-based estimation nor rigid-body identification provides them. PIVOT addresses this gap with a HIL measurement loop: each part's volume is corrected in its own PCA frame, an information-gain criterion suggests the next joint configuration, the operator adjusts the object to it, and the robot records one fixed excitation orbit whose wrenches update the part densities and their intervals. On three real objects, the corrected meshes reduce the per-part volume error to $7.07\%$ on average, and the identified densities reach an average error of $12.33\%$, whereas the vision baselines err by up to $710\%$. On simulated chains, the loop scales to eleven unknowns, and its systematic errors divide cleanly: volume error sets the density accuracy, whereas joint-angle error only increases the number of rounds. On the real robot, the identified assets recover the part-wise density ordering that the vision baselines miss and, unlike the assets before PIVOT, reproduce the motion of the real objects when pushed and released.

Future work will address the hardware limits observed in Sec.~\ref{sec:real} with a lower-drift sensor and more accurate pose tracking. Real-time joint-angle estimation would also remove the operator and allow dynamic excitation, extending the method to the inertia tensor and the joint friction and damping.


\begingroup
\bibliographystyle{IEEEtran}
\bibliography{reference}
\endgroup

\end{document}